\documentclass[preprint,12pt]{elsarticle}

\usepackage{graphicx}%
\usepackage{multirow}%
\usepackage{amsmath,amssymb,amsfonts}%
\usepackage{amsthm}%
\usepackage{mathrsfs}%
\usepackage{xcolor}%
\usepackage{textcomp}%
\usepackage{manyfoot}%
\usepackage{booktabs}%
\usepackage{algorithm}%
\usepackage{algorithmicx}%
\usepackage{algpseudocode}%
\usepackage{hyperref} 
\usepackage{listings}%
\usepackage{rotating}

\begin{document}

\begin{frontmatter}



\title{An Improved Nutcracker Optimization Algorithm with Competitive and Cooperative Strategies for Constrained Optimization Problems}
\author[lablel1,lablel2,lablel3]{Jiahao Liu}
\ead{1741954126@qq.com}
\author[lablel1,lablel2,lablel3]{Dexin Liang}
\author[lablel1,lablel2,lablel3]{Zhiping Ouyang}
\author[lablel1,lablel2,lablel3]{Junhao Peng\corref{cor1}}
\ead{pengjh@gzhu.edu.cn}
\cortext[cor1]{Corresponding author}
 \affiliation[lablel1]{organization={School of Mathematics and Information Science, Guangzhou University},
             city={Guangzhou},
            postcode={510006},
             state={Guangdong},
            country={China}}
 \affiliation[lablel2]{organization={Guangzhou Center for Applied Mathematics, Guangzhou University},
             city={Guangzhou},
            postcode={510006},
             state={Guangdong},
            country={China}}
 \affiliation[lablel3]{organization={Guangdong Provincial Key Laboratory co-sponsored by the Province and City of Information Security Technology, Guangzhou University},
             city={Guangzhou},
            postcode={510006},
             state={Guangdong},
            country={China}}            


\begin{abstract}
To address the challenges in constrained optimization problems (COPs), such as sparse feasible regions and the coexistence of conflicts between objective functions and constraints, this paper proposes a Competitive-Cooperative Bi-strategy Nutcracker Optimization Algorithm (CCBiNOA). The algorithm employs the Competition and Cooperation Evolutionary Framework (CCEF)  for constraint handling, utilizing the dual-strategy Nutcracker Optimization Algorithm (NOA) as its core search engine. It further incorporates the restart strategy from the Search and Rescue Optimization Algorithm (SAR) and the local escape mechanism of the Artificial Bee Colony (ABC) algorithm, thereby significantly enhancing its global exploration capability in highly discontinuous feasible regions. Experimental validation conducted across 13 classical constrained test functions and the CEC2010 benchmark suite demonstrates that CCBiNOA exhibits outstanding feasible solution discovery capability and convergence performance in low-dimensional, highly constrained problems, while maintaining competitive efficacy in high-dimensional constrained scenarios. In summary, CCBiNOA establishes an effective paradigm for intelligent constrained optimization, offering a dual capability for feasibility maintenance and global exploration. This approach holds promising potential for broad engineering applications.
\end{abstract}


\begin{highlights}
\item Proposed CCBiNOA integrates Competition and Cooperation Evolutionary Framework with dual-strategy Nutcracker Optimization Algorithm for enhanced constrained optimization.
\item Novel restart strategy from SAR and local escape operator from ABC significantly improve global exploration in discontinuous feasible regions.
\item Experimental results on 13 classical functions and CEC2010 benchmark demonstrate superior convergence and feasibility maintenance.
\item CCBiNOA establishes effective paradigm for intelligent optimization with dual capability in feasibility maintenance and global exploration. 
\end{highlights}


\end{frontmatter}



\section{Introduction}\label{sec1}

Constrained optimization problems (COPs) are widely encountered in various real-world engineering and scientific applications, such as structural design, power dispatching, path planning, chemical process optimization, and resource allocation \cite{ref1}. These problems typically consist of an objective function and a set of constraints, aiming to minimize or maximize the objective value while satisfying all constraints. In general, a COP can be formally defined as:

\begin{equation}
\begin{aligned}
\min_{\mathbf{x} \in \mathbb{R}^n} \quad & f(\mathbf{x}) \\
\text{s.t.} \quad & g_i(\mathbf{x}) \leq 0, \quad i = 1, 2, \dots, m_1, \\
& h_j(\mathbf{x}) = 0, \quad j = 1, 2, \dots, m_2, \\
& \mathbf{x} \in \Omega \subseteq \mathbb{R}^n,
\end{aligned}
\label{eq:cop1}
\end{equation}
where $f(\mathbf{x})$ is the objective function, $g_i(\mathbf{x})$ and $h_j(\mathbf{x})$ represent inequality and equality constraints respectively, $\Omega$ is the decision domain, and $\mathbf{x}$ is a $D$-dimensional decision variable.

In real-world scenarios, complex COPs often exhibit characteristics such as discontinuity and non-differentiability. Traditional methods for solving constrained optimization problems---such as quasi-Newton methods \cite{ref2} and conjugate gradient methods \cite{ref3}---typically rely on gradient information \cite{ref4}, making them less effective when confronted with nonsmooth objective landscapes, high dimensionality, or intricate constraint structures. In contrast, heuristic algorithms, which do not depend on gradient information and possess strong global search capabilities, have emerged as effective tools for addressing complex COPs. Their adaptability is particularly evident in solving nonlinear, multimodal, and highly constrained problems.

Heuristic algorithms designed to solve combinatorial optimization problems (COPs) typically consist of two core components. The first is the search algorithm itself, such as the Grey Wolf Optimizer (GWO) \cite{ref5}, Goose Optimization Algorithm (GOA) \cite{ref6}, and Particle Swarm Optimization (PSO) \cite{ref7}. The second component is the constraint handling technique (CHT), which guides the search process toward the feasible region. Existing CHT approaches include penalty function methods \cite{ref8}, superiority of feasible solutions \cite{ref9}, stochastic ranking mechanisms \cite{ref10}, $\varepsilon$-constraint methods \cite{ref11}, and multi-objective-based constraint handling strategies \cite{ref12}.

In recent years, a number of heuristic algorithms have emerged as effective approaches for solving constrained optimization problems (COPs). Examples include the Search and Rescue Optimization Algorithm (SAR) employing the $\varepsilon$-constraint methods \cite{ref13}; the C2oDE algorithm, which integrates the feasible solution prioritization strategy with the $\varepsilon$-constraint ranking mechanism \cite{ref14}; the CORCO algorithm, which updates and replaces candidate solutions by leveraging the ``correlation'' between the constraint functions and the objective function \cite{ref15}; and the DeCODE algorithm, which solves constrained optimization problems by transforming them into bi-objective optimization problems through the introduction of an overall constraint violation metric \cite{ref16}.In 2024, Li et al. \cite{ref17} proposed the Competition and Cooperation Evolutionary Framework (CCEF), which integrates multiple constraint handling techniques (CHTs) within a unified framework. It is further enhanced by an improved Differential Evolution-based operator (EO), forming a robust heuristic algorithm for solving COPs. The CCEF framework maintains multiple subpopulations, each guided by a distinct CHT, and dynamically allocates computational resources based on historical performance. It also promotes information exchange and collaboration among subpopulations, thereby improving overall search efficiency and adaptability. The EO operator achieves a balance between population diversity and global convergence by combining two DE strategies through a hybrid mechanism that adapts based on heuristic and historical information. Experimental results on benchmark suites such as CEC2006, CEC2010, and CEC2017 demonstrate the effectiveness of the proposed algorithm.

Despite substantial progress, solving complex COPs still presents two key challenges: (1) Feasible region sparsity---as seen in several problems from the CEC2010 benchmark set, feasible solutions may occupy a near-zero portion of the search space, causing the algorithm to frequently get stuck in infeasible areas and struggle to find or maintain feasible solutions; (2) Objective-constraint conflict---near-optimal solutions often reside in regions with more stringent constraints, increasing the likelihood of violations as the search approaches optimality.

Although the algorithm proposed by Li et al. \cite{ref17} demonstrates strong performance on benchmark suites such as CEC2006, CEC2010, and CEC2017, its performance is less satisfactory on low-dimensional, highly constrained test functions. The EO operator, upon which the algorithm relies, tends to exhibit coarse search granularity in low-dimensional spaces. This characteristic often hinders its ability to locate the optimal solution within the feasible region within a limited number of iterations. Moreover, the algorithm's resource allocation mechanism exhibits a high dependence on subpopulations. Should the main search operator lack sufficient search refinement or effective escape ability, the overall optimization process is prone to becoming trapped in local regions. This tendency can lead to unstable solution quality and a drop in the feasibility rate.

To address the limitations observed in current algorithms, this study proposes a comprehensive and improved approach. The method is built upon the CCEF as the constraint-handling architecture and employs the Nutcracker Optimization Algorithm (NOA) \cite{ref18} as the primary search engine. Additionally, it incorporates the restart mechanism from the Search and Rescue Optimization Algorithm (SAR) and the local escape strategy from the Artificial Bee Colony (ABC) algorithm \cite{ref19}. First, the original NOA is enhanced to develop a Bi-strategy Nutcracker Optimization Algorithm (BiNOA), in which the two inherent search strategies of NOA are executed in parallel. Each strategy generates an independent subpopulation, and their outputs are integrated through a greedy fusion mechanism to promote population diversity. Next, BiNOA is embedded into the CCEF framework, replacing the original Differential Evolution (DE)-based EO operator as the main search driver. This integration results in a cooperative optimization system that combines diverse search strategies with structural adaptability by leveraging multiple constraint-handling techniques (CHTs). To further strengthen the global search capability of the algorithm in highly discontinuous feasible landscapes, two escape mechanisms are introduced: (1) Restart mechanism: Inspired by SAR, this mechanism detects premature convergence or population stagnation and triggers a global restart to reintroduce search dynamics. (2) Local escape mechanism: Borrowed from the ABC algorithm \cite{ref19}, this strategy guides individuals to escape from locally stagnant regions and re-explore the global space when no improvement is observed. The synergy between these two mechanisms significantly enhances the algorithm's robustness, particularly in scenarios where the feasible region is extremely sparse or fragmented.

The remainder of this paper is organized as follows. Section 2 reviews the basic principles of the Nutcracker Optimization Algorithm (NOA) and the Competition and Cooperation Evolutionary Framework (CCEF). Section 3 presents the main ideas and detailed process of our proposed Competitive-Cooperative Bi-strategy Nutcracker Optimization Algorithm (CCBiNOA). Section 4 presents the experimental results of CCBiNOA on 13 classical constrained optimization problems (COPs), as well as on the CEC2010 benchmark suites. Section 5 concludes the paper and outlines potential directions for future research.

\section{METHODOLOGICAL FOUNDATIONS: THE NUTCRACKER OPTIMIZATION ALGORITHM AND CCEF}\label{sec2}

This section introduces the workflow of the original Nutcracker Optimization Algorithm (NOA) and outlines the main components of the Competition and Cooperation Evolutionary Framework (CCEF).

The Nutcracker Optimization Algorithm (NOA) is a novel heuristic algorithm proposed by Abdel-Basset et al. in 2023 \cite{ref18}. It incorporates two core strategies: the Foraging and Caching Strategy and the Cache Search and Retrieval Strategy. During each iteration, one of these strategies is randomly selected for execution. A detailed description of the NOA algorithm is provided in Appendix A.1.

The Competition and Cooperation Evolutionary Framework (CCEF), proposed by Li et al. in 2024 \cite{ref17}, simultaneously considers four different types of Constraint Handling Techniques (CHTs), each assigned an independent population. This section introduces these four CHTs: Feasibility Priority (FP), Evolutionary Constraint (EC) \cite{ref20}, Decomposition-based Multi-objective Optimization (DeMO) \cite{ref21}, and Constraint-Overall Ranking (COR) \cite{ref22}. Within the constructed technology pool, FP and EC provide a stable convergence foundation and reasonable search guidance, whereas DeMO and COR further expand the feasible solution space and enhance solution quality and diversity through strategic learning.
The main components of the CCEF framework can be summarized as follows:
\begin{enumerate}
    \item Initialize a population of size $N$ for each CHT using Eq.~(2), and initialize the memory matrix $\mathbf{R}$ as well as the selection probability vector $\mathbf{p}$.
    
    \item Based on the selection probabilities $\mathbf{p}$, select one population from the four populations via a roulette wheel selection to serve as the primary population.
    
    \item Evolve the selected primary population collaboratively with the other three populations to generate a parent population $\mathbf{HP}$.
    
    \item Update $\mathbf{HP}$ using the Evolutionary Operator (EO) to obtain the updated population $\mathbf{O}$.
    
    \item Perform a greedy replacement between population $\mathbf{O}$ and the populations of all CHTs.
    
    \item Update the memory matrix $\mathbf{R}$ and the selection probability vector $\mathbf{p}$.
\end{enumerate}

A detailed description of the CCEF framework can be found in Appendix A.2.
\section{THE COMPETITIVE-COOPERATIVE BI-STRATEGY NUTCRACKER OPTIMIZATION ALGORITHM (CCBINOA)}\label{sec3}

To address the dual challenges of sparse feasible regions and objective--constraint conflicts in complex constrained optimization problems, this paper develops a novel optimization framework based on the Nutcracker Optimization Algorithm (NOA), designed to enhance search robustness and feasibility preservation. While NOA provides certain search diversity through its nature-inspired mechanisms, it faces limitations in local exploitation and is prone to premature convergence when tackling highly constrained and discontinuous feasible spaces.

Meanwhile, existing advanced multi-strategy frameworks---such as the Competition and Cooperation Evolutionary Framework (CCEF)---demonstrate strong adaptability in high-dimensional complex problems, but still suffer drawbacks in low-dimensional scenarios. On one hand, the Evolutionary Operator (EO) in CCEF offers solid global search capability, yet struggles to navigate finely within sparse feasible domains. On the other hand, information exchange between subpopulations in CCEF is primarily structural, lacking dynamic, individual-level escape mechanisms, which weakens its ability to avoid local optima.

Based on these observations, we propose a novel model---the Competitive-Cooperative Bi-Strategy Nutcracker Optimization Algorithm (CCBiNOA)---which integrates a bi-strategy version of the NOA with a multi-subpopulation co-evolutionary framework. Building upon the strengths of CCEF, the proposed algorithm introduces a Bi-strategy Nutcracker structure (BiNOA), enabling parallel execution of two complementary NOA strategies to improve adaptability in fragmented feasible landscapes. Furthermore, to enhance both local escape capability and global search diversity, the algorithm incorporates Artificial Bee Colony (ABC) and Search and Rescue (SAR) strategies, establishing a two-level escape mechanism at both the individual and population levels.

The remainder of this section introduces the two core components of CCBiNOA: the Bi-strategy Nutcracker Optimization Algorithm (BiNOA) and the multi-level escape mechanism.
\subsection{Bi-strategy Nutcracker Optimization Algorithm (BiNOA)}\label{subsec2}

In the original Nutcracker Optimization Algorithm (NOA), two core search strategies are employed: the Foraging and Storing Strategy and the Caching and Retrieving Strategy. In each iteration, the algorithm randomly selects one of these strategies with equal probability to update individuals. However, in the context of complex constrained optimization problems, the updating process of individuals is not solely driven by the objective function, but must also ensure strict feasibility with respect to the constraints. Under such conditions, relying on a single search strategy often leads the population to become trapped near local optima, ultimately reducing the overall evolutionary potential of the algorithm.
Based on this, the present study proposes the Bi-strategy Nutcracker Optimization Algorithm (BiNOA), which simultaneously executes both search strategies in each iteration to generate two offspring populations, O1 and O2. Given that constraint handling techniques (CHTs) are necessary to evaluate solutions in constrained optimization, the selected primary CHT (denoted as k) from the CCEF framework is employed to evaluate both O1 and O2. Individuals with better quality are then chosen from a pairwise comparison to form the final offspring population O.
The relevant pseudocode is presented in Algorithm 1. First, an initial population O of size N is generated. Then, the parent population P is updated using Eqs. (2) and (A4) to produce offspring O1. Subsequently, P is updated again via Eqs. (A5), (A6), (A7), and (A16) to generate the second offspring population O2. Finally, using the k-th CHT, individuals in O1 and O2 are evaluated and compared one-to-one, with superior individuals retained in O.

\begin{algorithm}
\caption{Bi-strategy Nutcracker Optimization Algorithm (BiNOA)}
\label{alg:binoa}
\begin{algorithmic}[1]
\State \textbf{Input:} $\mathbf{HP}$: Parent population, $K$: Main CHT number from roulette selection, $N$: Population size
\State \textbf{Output:} $\mathbf{O}$: Offspring population
\State Initialize an empty population $\mathbf{O}$ with size $N$
\State Update parent population $\mathbf{HP}$ using Eqs.~(2), (A4) to generate offspring population $\mathbf{O}_1$
\State Update parent population $\mathbf{HP}$ using Eqs.~(A5), (A6), (A7) and (A16) to generate offspring population $\mathbf{O}_2$
\For{$i = 1$ to $N$}
    \State Evaluate $\mathbf{O}_{i,1}$ and $\mathbf{O}_{i,2}$ using $\text{CHT}_K$, and retain better solution into population $\mathbf{O}$
\EndFor
\State \textbf{return} $\mathbf{O}$
\end{algorithmic}
\end{algorithm}

This improvement offers the following advantages: On the one hand, the two strategies exhibit distinct search preferences—one favoring local exploitation and the other promoting global exploration—whose combination leads to a more balanced search process. On the other hand, by generating offspring through both strategies in parallel and selecting the better individuals via a constraint-handling mechanism, the algorithm can improve overall population quality while maintaining feasibility. Moreover, the simultaneous execution of both strategies enhances the algorithm’s robustness and facilitates adaptation to various types of constrained optimization problems.

\subsection{Escape Strategies from Local Optima}\label{subsec2}

In complex constrained optimization, algorithms must not only address issues such as compact feasible regions and uneven search space distribution, but also possess the ability to avoid premature convergence. Particularly, when the majority of individuals in the population enter a stagnant state, the algorithm may repeatedly hover around suboptimal solutions, significantly degrading convergence quality and efficiency. To enhance the exploration capability, this study introduces escape mechanisms at both the individual and population levels.

At the individual level, the concept of escaping local optima is inspired by the Artificial Bee Colony (ABC) algorithm \cite{ref19}. Specifically, if an individual's position remains unchanged for more than $\xi$ consecutive generations, its position is updated using 

\begin{equation}
X_i(t) = X_i(t) + \bigl(\alpha \cdot \cos(\theta) \cdot (U - L) + L\bigr)
\label{eq:escape}
\end{equation}

If the new position fails to yield an improvement, the original position is retained. This approach enables the individual to re-explore the entire solution space with a random direction and step size, enhancing its ability to escape local optima.

At the population level, this study incorporates the restart strategy inspired by the Search and Rescue Optimization (SAR) algorithm \cite{ref13}. This strategy reinitializes the entire population to prevent convergence toward low-quality solution regions. In this work, the triggering condition for the restart mechanism has been modified. The mechanism is activated when the following conditions are simultaneously satisfied:

\begin{itemize}
    \item The problem dimension satisfies $D \geq 10$;
    \item The variance of more than half of the dimensions in the population is below a predefined threshold $\psi$;
    \item At least one feasible solution exists in the current population.
\end{itemize}

To prevent excessive overhead caused by frequent restarts, a maximum number of restarts $K$ is defined. Additionally, the algorithm monitors the interval between two consecutive restarts; if this interval is shorter than a predefined threshold $\eta$, subsequent restarts are terminated. After each restart, the current population is recorded. Once the maximum restart count is reached, the algorithm compares the global best individuals from all historical populations and selects the best-performing one as the current population for continued optimization.

The detailed procedure is shown in Algorithm 2. First, the number of dimensions in population $\mathbf{O}$ with variance below threshold $\psi$ is calculated. If the restart conditions are satisfied, the restart process is triggered. If this is the first restart (i.e., $\text{restart\_number} = 1$), the current iteration count $t$ is stored in a temporary variable $\text{iter\_temp}$. For subsequent restarts, the algorithm checks whether the interval between the current iteration and the last restart exceeds the maximum allowable gap. If $t - \text{iter\_temp} \geq \eta$, restarts are disabled ($\text{restart\_flag} = \text{false}$); otherwise, $\text{iter\_temp}$ is updated to the current iteration $t$.

To avoid frequent restarts in early stages, if the restart flag has been set to false or the current iteration exceeds a predefined threshold but only one restart has occurred ($\text{restart\_number} = 1$), the restart logic is skipped in the current round. If the number of restarts has not exceeded the maximum $K$, all CHT populations are reinitialized, and the current offspring population $\mathbf{O}$ is stored in a historical set $\mathbf{O}_s$ for later selection. The restart count is then incremented by one.

When the number of restarts exceeds the maximum allowed $K$, the algorithm selects the best-performing population from the historical archive $\mathbf{O}_s$ to replace the current population $\mathbf{O}$, and sets $\text{restart\_flag} = \text{false}$ to prevent further restarts.

\begin{algorithm}
\caption{Restart Strategy}
\label{alg:restart}
\begin{algorithmic}[1]
\State \textbf{Input:} $\text{count}[i]$: The number of consecutive iterations in which each individual remains unchanged, 
\State \quad $\mathbf{O}$: Offspring population, $D$: Dimension, $\psi$: Variance threshold,
\State \quad $K$: Maximum number of restarts, $\mathbf{X}^*$: Global best solution,
\State \quad $\text{restart\_number}$: Number of restarts, $t$: Current iteration count,
\State \quad $\eta$: Maximum allowed interval between two restarts, $\text{restart\_flag}$: Restart flag,
\State \quad $\text{Counts}$: Compute the number of dimensions whose variance is less than $\psi$.
\State \textbf{Output:} $\mathbf{O}$: offspring population.

\If{$(\text{counts} \geq D/2) \land (\mathbf{X}^* \text{ is a feasible solution}) \land (D \geq 10)$}
    \If{$\text{restart\_number} = 1$}
        \State $\text{iter\_temp} = t$
    \Else
        \If{$t - \text{iter\_temp} \geq \eta$}
            \State $\text{restart\_flag} = \text{false}$
        \Else
            \State $\text{iter\_temp} = t$
        \EndIf
    \EndIf
    
    \If{$(\text{restart\_flag} = \text{false}) \lor ((t > \eta) \land (\text{restart\_number} = 1))$}
        \State $\text{restart\_flag} = \text{false}$
        \State \textbf{return}
    \EndIf
    
    \If{$\text{restart\_number} \leq K$}
        \State Initialize the populations for all CHTs
        \State Store the current offspring population $\mathbf{O}$ into the set $\mathbf{O}_s$
        \State $\text{restart\_number} = \text{restart\_number} + 1$
        \If{$\text{restart\_number} > K$}
            \State Select the best population from $\mathbf{O}_s$ and assign it to $\mathbf{O}$
            \State $\text{restart\_flag} = \text{false}$
        \EndIf
    \EndIf
\EndIf
\State \textbf{return} $\mathbf{O}$
\end{algorithmic}
\end{algorithm}

\subsection{Competitive-Cooperative Bi-Strategy Nutcracker Optimization Algorithm (CCBiNOA)}\label{subsec2}

To fully exploit the search capabilities of the BiNOA algorithm for solving complex constrained optimization problems, it is embedded into the Competitive and Cooperation Evolutionary Framework (CCEF), resulting in a hybrid constraint-solving framework. The CCEF is designed to enhance adaptability and robustness across various types of constraints through the cooperative evolution of multiple Constraint Handling Techniques (CHTs). In its original formulation, each CHT corresponds to an independent subpopulation and is updated using a primary search operator, such as the Differential Evolution-based Evolutionary Operator (EO). The algorithm dynamically allocates computational resources to each CHT based on its historical performance and facilitates inter-population information exchange through parent recombination and offspring diffusion.

In this study, the original search operator EO within the CCEF framework is replaced by the proposed BiNOA algorithm. Specifically, during each iteration, the primary CHT index $k$ is selected using a roulette wheel selection mechanism, followed by the generation of a parent population. This population is then updated using BiNOA, which simultaneously employs two distinct search strategies to produce two offspring subpopulations. These are subsequently evaluated using the selected primary CHT, and the superior solutions are merged to form the final offspring population. Moreover, both individual-level and population-level escape strategies are integrated after BiNOA to effectively prevent the population from becoming trapped in local optima.

The corresponding pseudocode is presented in Algorithm 3. Initially, the algorithm creates an initial population of size $N$ for each CHT and initializes the reward memory matrix $\mathbf{R}$ along with the population selection probability vector $\mathbf{P}$. The restart counter is set to zero ($\text{restart\_number} = 0$), and the restart flag is activated ($\text{restart\_flag} = \text{true}$). The main evolutionary loop is then executed until the termination condition is met.

In each iteration, the memory matrix $\mathbf{R}$ is updated using Eqs.~(20), (A21), and (A22), while the selection probabilities for all subpopulations are adjusted according to historical performance via Eq.~(A19). A roulette wheel selection mechanism is used to select one of the four subpopulations as the main population. From the selected main population, a parent population is generated and evolved using Algorithm~\ref{alg:binoa} to produce a new offspring population $\mathbf{O}$.

To prevent premature convergence, individual-level monitoring is employed. For each individual $i \in [1, N]$, if no update occurs in the current iteration, its stagnation counter $\text{count}[i]$ is incremented; otherwise, the counter is reset to zero. When an individual's stagnation counter reaches a predefined threshold, its position is updated using Eq.~(\ref{eq:escape}), and the newly generated solution is compared against the original using the feasibility-preserving (FP) strategy. The better solution is retained, and the counter is reset.

At the population level, Algorithm~\ref{alg:restart} is invoked, with the current offspring population $\mathbf{O}$, restart count, restart flag, and associated thresholds passed as inputs. Finally, all collaborative subpopulations are updated in preparation for the next generation. Upon termination, the global best solution obtained throughout the search process is returned as the final output.

\begin{algorithm}
\caption{CCBiNOA}
\label{alg:ccbinoa}
\begin{algorithmic}[1]
\State \textbf{Input:} $N$: Population size of each CHT, $T$: Number of CHTs,
\State \quad $p_r$: parent recombination probability, $\xi$: Threshold for consecutive no-update iterations per individual,
\State \quad $\psi$: Variance threshold for dimension diversity assessment,
\State \quad $\eta$: Maximum number of iterations between two consecutive restart triggers,
\State \quad $K$: Upper bound on the number of restarts.
\State \textbf{Output:} $\mathbf{X}^*$: The global optimal solution.

\State Initialize the populations $\mathbf{P}_t$ of size $N$ for each CHT, $t = 1, \dots, 4$
\State Initialize the memory matrix $\mathbf{R}$ and the selection probabilities $\mathbf{p}$
\State Initialize variables: $\text{restart\_number} = 0$, $\text{restart\_flag} = \text{true}$
\While{Termination condition not met}
    \State Update memory matrix $\mathbf{R}$ using Eqs.~(20), (A21), and (A22)
    \State Update selection probabilities $\mathbf{p}$ using Eq.~(A19)
    \State Select a population $\mathbf{P}_k$ as the main population from the four populations using roulette wheel selection based on $\mathbf{p}$
    \State Generate the parent population $\mathbf{HP}$
    \State Apply Algorithm~\ref{alg:binoa} to the parent population $\mathbf{HP}$ to generate the offspring population $\mathbf{O}$
    \For{$i = 1$ to $N$}
        \If{individual $i$ is not updated in the current iteration}
            \State $\text{count}[i] = \text{count}[i] + 1$
        \Else
            \State $\text{count}[i] = 0$
        \EndIf
        \If{$\text{count}[i] = \xi$}
            \State Update individual $i$ using Eq.~(\ref{eq:escape})
            \State Use FP to evaluate the old and new positions, keep the better
            \State $\text{count}[i] = 0$
        \EndIf
    \EndFor
    \State Call Algorithm~\ref{alg:restart} with inputs ($\text{restart\_number}$, $\text{restart\_flag}$, $\psi$, $\eta$, $K$, $\mathbf{O}$)
    \State Update populations $\mathbf{P}_t$, $t = 1, \dots, 4$
\EndWhile
\State \textbf{return} $\mathbf{X}^*$
\end{algorithmic}
\end{algorithm}

\section{EXPERIMENTAL EVALUATION}\label{sec4}

This section presents an in-depth evaluation of the CCBiNOA algorithm on 13 benchmark constrained functions, as well as on the CEC 2010 test suites with 10 and 30 dimensions \cite{ref23}, where the characteristics of these benchmark constrained functions are shown in Table B1 and Table B2 of Appendix B respectively. To measure computational cost, we adopt the number of function evaluations (FEs) instead of iteration count. The FE metric captures the total number of objective and constraint function calls during the optimization process, making it a standard measure for comparing heuristic and metaheuristic algorithms.

In constrained optimization, each newly generated solution typically requires an objective function evaluation followed by constraint feasibility verification. Each complete process is regarded as a single FE.

To assess the algorithm's effectiveness in constrained problem-solving, we conducted 25 independent runs of CCBiNOA on each benchmark function. The performance was evaluated based on convergence behavior and solution stability. The tolerance threshold for equality constraints was set to $10^{-4}$, meaning solutions violating these constraints within this margin were treated as feasible.

To quantify the algorithm's feasibility-preserving capability, we introduce the Feasibility Rate (FR) as an auxiliary indicator. FR is defined as the proportion of runs in which at least one feasible solution was obtained, reflecting the algorithm's ability to find and maintain feasible solutions under strict constraints.

In the performance comparison tables, ``Best'', ``Mean'', ``Worst'', and ``Std'' respectively denote the best, average, worst, and standard deviation of the obtained results across 25 runs. ``NAN'' indicates missing values. Bold font highlights the best results, while an asterisk ``*'' denotes that not all 25 runs yielded feasible solutions, indicating occasional instability.

To determine whether the observed performance differences between algorithms are statistically significant, we apply the Wilcoxon signed-rank test with a significance level of 0.05. This non-parametric test enables pairwise algorithm comparisons without assuming data normality. Furthermore, to rank all competing algorithms globally, we use the Friedman test, a rank-based non-parametric method for comparing multiple algorithms across multiple test problems. The experimental parameter settings are summarized in Table B3 of Appendix B.

\subsection{Results on 13 Benchmark Constrained Optimization Problems}\label{subsec2}

To comprehensively evaluate CCBiNOA's performance, we conducted tests on 13 benchmark constrained optimization problems and performed comparative analyses with six established heuristic algorithms: C2oDE \cite{ref14}, CORCO \cite{ref15}, DeCODE \cite{ref16}, FROFI \cite{ref24}, CAL\_SHADE \cite{ref25}, and LSHADE44 \cite{ref26}. The first four algorithms implement distinct cooperative hybrid strategies (CHTs), exemplifying contemporary advancements in diversified heuristic algorithm design. The remaining two algorithms have consistently achieved excellent performance in international competitions and standardized benchmark evaluations. Their widespread adoption in solving complex constrained optimization problems stems from their demonstrated representativeness and competitive superiority.

Table~1 provides a comparison of the statistical results between CCBiNOA and six established heuristic algorithms against 13 benchmark constrained optimization problems. It is evident that CCBiNOA satisfies the constraints for all test problems, achieving a 100\% feasibility rate. For problems g01, g08, g10, g11, and g12, CCBiNOA ranks either first or ties for the best in terms of mean performance. Moreover, its standard deviations on g01, g08, g11, and g12 are remarkably low, highlighting its outstanding stability and optimization capability. Although CCBiNOA shows slightly inferior average performance and less stability than C2oDE on g04, its overall performance remains commendable. For problems such as g02, g03, g05, g06, g07, g09, and g13, the differences in mean performance between CCBiNOA and the best-performing algorithms are relatively small, suggesting that CCBiNOA still demonstrates good competitiveness and robustness across a variety of problem landscapes.

\begin{sidewaystable}[htbp]
\centering
\scriptsize
\caption{PERFORMANCE STATISTICS OF CCBiNOA ON 13 STANDARD BENCHMARK CONSTRAINED PROBLEMS OVER 25 INDEPENDENT RUNS}
\label{tab:performance_13benchmarks_horizontal}
\begin{tabular}{@{}lcccccccc@{}}
\toprule
\textbf{Prob.} & \textbf{Metric} & \textbf{CCBiNOA} & \textbf{LSHADE44} & \textbf{C2oDE} & \textbf{CAL\_S} & \textbf{CORCO} & \textbf{DeCODE} & \textbf{FROFI} \\
\midrule
g01 & Best & -1.47E+01 & -1.18E+01 & -1.38E+01 & -1.03E+01 & -6.00E+00 & -1.06E+01 & -7.59E+00 \\
    & Mean & \textbf{-1.45E+01} & -1.11E+01 & -1.22E+01 & -8.58E+00 & -5.57E+00 & -9.23E+00 & -5.86E+00 \\
    & Std  & 1.58E-01 & 6.70E-01 & 7.93E-01 & 6.95E-01 & 5.73E-01 & 8.59E-01 & 7.61E-01 \\
\addlinespace
g02 & Best & -7.28E-01 & -4.05E-01 & -8.04E-01 & -5.25E-01 & -4.79E-01 & -7.59E-01 & -7.99E-01 \\
    & Mean & -6.31E-01 & -1.83E-01 & \textbf{-7.92E-01} & -4.56E-01 & -3.98E-01 & -7.43E-01 & -7.85E-01 \\
    & Std  & 5.87E-02 & 5.68E-02 & 1.27E-02 & 2.51E-02 & 3.40E-02 & -1.72E+00 & 1.05E-02 \\
\addlinespace
g03 & Best & -1.00E+00 & -6.85E-01 & -9.85E-01 & -7.58E-01 & -1.00E+00 & -1.00E+00 & -5.21E-01 \\
    & Mean & -9.87E-01 & -1.99E-01 & -7.53E-01 & -4.21E-01 & -4.80E-01 & \textbf{-1.00E+00} & -8.60E-02 \\
    & Std  & 1.69E-02 & 1.23E-01 & 1.22E-01 & 1.89E-01 & 5.10E-01 & 9.13E-04 & 1.14E-01 \\
\addlinespace
g04 & Best & -3.06E+04 & NAN & -3.07E+04 & NaN & -3.03E+04 & -3.06E+04 & -3.07E+04 \\
    & Mean & -3.05E+04 & NaN & \textbf{-3.07E+04} & NaN & -2.96E+04 & -3.06E+04 & -3.06E+04 \\
    & Std  & 5.83E+01 & NaN & 1.40E-05 & NaN & 4.11E+02 & 3.21E+01 & 1.35E+01 \\
\addlinespace
g05 & Best & 5.13E+03 & 5.13E+03 & 5.13E+03 & 5.13E+03 & NaN & 5.13E+03 & NaN \\
    & Mean & 5.16E+03 & 5.65E+03 & \textbf{5.13E+03} & 5.35E+03 & NaN & 5.16E+03 & NaN \\
    & Std  & 9.56E+01 & 3.33E+02 & 8.50E-05 & 2.81E+02 & NaN & 3.84E+01 & NaN \\
\addlinespace
g06 & Best & -6.96E+03 & NaN & -6.96E+03 & -6.96E+03 & -6.63E+03* & -6.96E+03 & -6.96E+03 \\
    & Mean & -6.90E+03 & NaN & \textbf{-6.96E+03} & -4.31E+03 & -4.55E+03* & -6.95E+03 & -6.92E+03 \\
    & Std  & 5.47E+01 & NaN & 1.47E-03 & 2.40E+03 & 1.22E+03* & 6.08E+00 & 9.69E+01 \\
\addlinespace
g07 & Best & 2.38E+01 & 3.65E+01 & 2.36E+01 & 5.94E+01 & 2.50E+01 & 2.72E+01 & 2.54E+01 \\
    & Mean & 2.46E+01 & 7.63E+01 & \textbf{2.47E+01} & 9.66E+01 & 2.86E+01 & 2.94E+01 & 2.90E+01 \\
    & Std  & 5.57E-01 & 3.34E+01 & 1.11E+00 & 1.85E+01 & 1.30E+00 & 1.01E+00 & 1.66E+00 \\
\addlinespace
g08 & Best & -9.58E-02 & -9.58E-02 & -9.58E-02 & -9.58E-02 & -9.58E-02 & -9.58E-02 & -9.58E-02 \\
    & Mean & \textbf{-9.58E-02} & -9.52E-02 & \textbf{-9.58E-02} & -8.69E-02 & -5.91E-02 & \textbf{-9.58E-02} & \textbf{-9.58E-02} \\
    & Std  & 0.00E+00 & 4.69E-04 & 0.00E+00 & 2.16E-02 & 2.97E-02 & 1.19E-04 & 6.00E-06 \\
\addlinespace
g09 & Best & 6.81E+02 & 7.06E+02 & 6.81E+02 & 7.80E+02 & 1.06E+03 & 6.85E+02 & 6.82E+02 \\
    & Mean & 6.82E+02 & 7.74E+02 & \textbf{6.81E+02} & 9.63E+02 & 4.52E+04 & 6.89E+02 & 6.88E+02 \\
    & Std  & 6.86E-01 & 4.58E+01 & 0.00E+00 & 1.17E+02 & 2.01E+05 & 1.83E+00 & 3.10E+00 \\
\addlinespace
g10 & Best & 7.37E+03 & 9.09E+03* & 8.42E+03 & 9.74E+03 & NaN & 9.85E+03 & 8.36E+03 \\
    & Mean & \textbf{7.60E+03} & 1.23E+04* & 9.52E+03 & 1.07E+04 & NaN & 1.17E+04 & 1.15E+04 \\
    & Std  & 1.21E+02 & 4.80E+03* & 5.00E+02 & 5.41E+02 & NaN & 1.59E+03 & 1.88E+03 \\
\addlinespace
g11 & Best & 7.50E-01 & 7.50E-01 & 7.50E-01 & 7.50E-01 & 8.28E-01* & 7.50E-01 & 7.50E-01 \\
    & Mean & \textbf{7.50E-01} & 8.29E-01 & \textbf{7.50E-01} & 8.50E-01 & 9.87E-01* & 7.51E-01 & 7.50E-01 \\
    & Std  & 0.00E+00 & 7.75E-02 & 0.00E+00 & 9.37E-02 & 4.76E-02* & 7.26E-04 & 1.45E-04 \\
\addlinespace
g12 & Best & -1.00E+00 & -1.00E+00 & -1.00E+00 & -1.00E+00 & -1.00E+00 & -1.00E+00 & -1.00E+00 \\
    & Mean & \textbf{-1.00E+00} & \textbf{-1.00E+00} & \textbf{-1.00E+00} & \textbf{-1.00E+00} & \textbf{-1.00E+00} & \textbf{-1.00E+00} & \textbf{-1.00E+00} \\
    & Std  & 0.00E+00 & 1.47E-03 & 0.00E+00 & 0.00E+00 & 0.00E+00 & 0.00E+00 & 0.00E+00 \\
\addlinespace
g13 & Best & 8.47E-02 & 6.81E-01 & 5.39E-02 & 8.44E-02* & 5.39E-02 & 5.43E-02 & NaN \\
    & Mean & 6.63E-01 & 9.61E-01 & \textbf{7.23E-02} & 9.16E-01* & 9.01E-01 & 7.25E-02 & NaN \\
    & Std  & 3.38E-01 & 8.16E-02 & 7.97E-02 & 8.04E-01* & 2.10E-01 & 2.17E-02 & NaN \\
\bottomrule
\end{tabular}
\end{sidewaystable}

\subsection{Results on CEC 2010 Benchmark Constrained Optimization Problems}\label{subsec2}

Here we tested and recorded the performance of CCBiNOA on the CEC2010 benchmark suite, comparing it with six classical heuristic algorithms as described in Section~4.1. Additionally, we compared CCBiNOA with CCEF embedded with EO operator \cite{ref17}.

For the 10-dimensional problems in the CEC 2010 benchmark suite, as shown in Table~2, CCBiNOA achieves the best mean performance on 9 out of 18 test problems, ranking first overall. DeCODE follows, with the best average values on 6 functions. To further validate the statistical significance of performance differences, the Wilcoxon signed-rank test was conducted, and the results for the 10-dimensional CEC 2010 problems are shown in Table~3. At a 5\% significance level, CCBiNOA significantly outperforms LSHADE44, CAL\_SHADE, C2oDE, DeCODE, and CORCO on most problems, while no statistically significant differences are observed when compared with FROFI and CCEF.

Moreover, it is worth noting that CCBiNOA achieves a 100\% feasibility rate across all test functions except for problem C4, where the feasibility rate still reaches 80\%, demonstrating the algorithm's robustness and reliability in constraint handling.

In terms of individual function comparisons, CCBiNOA outperforms FROFI on 11 functions, performs comparably on 2, and falls slightly behind on 5. When compared with CCEF, CCBiNOA outperforms it on 12 functions, ties on 1, and is slightly inferior on 5.

Additionally, we conducted a Friedman test to obtain the overall ranking of all algorithms. CCBiNOA ranked second overall, closely following DeCODE with a rank score difference of only 0.1, further confirming its competitiveness and consistent performance. Detailed results are presented in Fig.~1.

For the 30-dimensional problems in the CEC 2010 benchmark suite, we found that CCBiNOA achieved the best mean values on three functions. Although this number is fewer than that of CAL\_SHADE (four) and CCEF (six), its mean performance on most test functions shows only marginal differences from the best-known averages. For example, on functions C5, C6, C7, C16, and C18, CCBiNOA's performance closely approaches the best results. Detailed experimental results are provided in Table~4.

It is also noteworthy that CCBiNOA achieves a feasibility rate of 88\% on function C12, second only to LSHADE44's perfect 100\%. However, it records a feasibility rate of 0\% on functions C4 and C11, and only 12\% on C3.

We also conducted the Wilcoxon signed-rank test on the 30-dimensional problems and found that, at a 5\% significance level, CCBiNOA significantly outperforms LSHADE44, CAL\_SHADE, C2oDE, DeCODE, and CORCO, while showing no statistically significant difference compared to FROFI and CCEF. Detailed test results are presented in Table~V.

Additionally, a Friedman test was performed to obtain a comprehensive ranking of all compared algorithms. CCBiNOA ranked second overall, trailing CCEF by only 0.2 points, further confirming its robustness and competitiveness. Detailed results can be found in Fig.~2.

\begin{sidewaystable}[htbp]
\centering
\scriptsize
\caption{PERFORMANCE STATISTICS OF CCBiNOA ON THE 10-DIMENSIONAL CEC 2010 CONSTRAINED BENCHMARK PROBLEMS}
\label{tab:cec2010_10d}
\begin{tabular}{@{}lccccccccc@{}}
\toprule
\textbf{Prob.} & \textbf{Metric} & \textbf{CCBiNOA} & \textbf{LSHADE44} & \textbf{CAL\_S} & \textbf{C2oDE} & \textbf{DeCODE} & \textbf{CORCO} & \textbf{FROFI} & \textbf{CCEF} \\
\midrule
C1 & Mean & -7.36E-01 & -4.49E-01 & -5.10E-01 & \textbf{-7.44E-01} & -7.35E-01 & -4.39E-01 & -7.28E-01 & -7.26E-01 \\
   & Std  & 1.56E-02 & 1.17E-01 & 4.53E-02 & 9.46E-03 & 1.80E-02 & 5.08E-02 & 9.28E-03 & 2.81E-02 \\
\addlinespace
C2 & Mean & \textbf{-2.2E+00} & -6.21E-01 & -9.06E-01 & -2.18E+00 & -2.21E+00 & NaN & -1.30E+00* & -2.00E+00 \\
   & Std  & 3.00E-06 & 4.83E-01 & 5.37E-01 & 2.52E-01 & 8.63E-02 & NaN & 8.89E-01* & 1.03E+00 \\
\addlinespace
C3 & Mean & \textbf{3.00E-06} & 5.20E+14* & 8.70E+04 & 8.52E+00 & 2.00E+12 & 0.00E+00* & 8.54E+00 & 3.29E+10 \\
   & Std  & 7.00E-06 & 5.60E+14* & 3.90E+05 & 1.77E+00 & 9.90E+12 & 0.00E+00* & 1.78E+00 & 1.64E+11 \\
\addlinespace
C4 & Mean & 1.17E-01* & 1.35E-01 & 1.43E+00 & \textbf{1.59E-03} & 8.62E-01 & NaN & NaN & 1.42E+00 \\
   & Std  & 3.29E-01* & 3.18E-01 & 4.14E+00 & 2.34E-04 & 3.21E+00 & NaN & NaN & 4.14E+00 \\
\addlinespace
C5 & Mean & \textbf{-4.84E+02} & 4.95E+02* & 3.17E+02* & -4.04E+02 & \textbf{-4.84E+02} & NaN & \textbf{-4.84E+02} & -2.30E+02 \\
   & Std  & 3.34E-03 & 8.53E+01* & 1.20E+02* & 8.46E+01 & 0.00E+00 & NaN & 1.00E-06 & 3.83E+02 \\
\addlinespace
C6 & Mean & -5.74E+02 & 5.64E+02 & 2.26E+02* & -5.55E+02 & \textbf{-5.79E+02} & \textbf{-5.77E+02} & NaN & -5.67E+02 \\
   & Std  & 2.18E+01 & 1.90E+02 & 2.23E+02* & 5.30E+01 & 0.00E+00 & 0.00E+00 & NaN & 1.84E+01 \\
\addlinespace
C7 & Mean & \textbf{0.00E+00} & \textbf{0.00E+00} & \textbf{0.00E+00} & 3.19E-01 & 7.97E-01 & 7.97E-01 & 9.13E+01 & 2.38E+09 \\
   & Std  & 0.00E+00 & 0.00E+00 & 0.00E+00 & 1.10E+00 & 1.63E+00 & 1.63E+00 & 1.20E+02 & 8.83E+09 \\
\addlinespace
C8 & Mean & 1.33E+02 & 1.62E+01 & 6.24E+00 & 6.60E+00 & 2.58E+01 & \textbf{6.38E-01} & 9.76E+00 & 4.30E+00 \\
   & Std  & 2.27E+02 & 3.53E+01 & 6.72E+00 & 7.85E+00 & 9.12E+01 & 1.49E+00 & 2.68E+00 & 6.14E+00 \\
\addlinespace
C9 & Mean & 2.54E+02 & 4.70E+13* & 1.96E+12 & 1.25E+10 & 3.02E+01 & 2.40E-01* & 9.45E+00 & \textbf{1.76E-01} \\
   & Std  & 6.76E+02 & 7.23E+12* & 1.91E+12 & 3.22E+10 & 5.18E+01 & 1.10E+00* & 2.51E+01 & 8.82E-01 \\
\addlinespace
C10 & Mean & 4.72E+02 & 3.92E+13* & 2.27E+11* & 1.05E+10 & 7.10E+01 & 4.15E-01* & 3.89E+01 & \textbf{0.00E+00} \\
   & Std  & 1.61E+03 & 1.66E+13* & 5.35E+11* & 3.53E+10 & 1.90E+02 & 1.41E+00* & 1.17E+01 & 0.00E+00 \\
\addlinespace
C11 & Mean & \textbf{-1.52E-03} & -1.21E-03 & -1.21E-03 & -1.40E-03 & \textbf{-1.52E-03} & -1.52E-03* & \textbf{-1.52E-03} & -1.52E-03* \\
   & Std  & 5.30E-05 & 1.29E-04 & 1.29E-04 & 3.90E-05 & 0.00E+00 & 0.00E+00* & 0.00E+00 & 0.00E+00* \\
\addlinespace
C12 & Mean & -4.59E+00 & 4.34E-01 & 6.07E+00* & \textbf{-3.90E+02} & \textbf{-6.06E+00} & -1.99E-01* & NaN & -1.91E+01 \\
   & Std  & 2.43E+01 & 2.63E+00 & 2.04E+01* & 1.74E+02 & 2.28E+01 & 0.00E+00* & NaN & 8.43E+01 \\
\addlinespace
C13 & Mean & -6.79E+01 & -5.14E+01 & -4.60E+01 & -5.24E+01 & -6.75E+01 & -6.84E+01* & -6.16E+01 & \textbf{-6.67E+01} \\
   & Std  & 1.44E+00 & 2.14E+00 & 2.69E+00 & 5.24E+00 & 1.75E+00 & 0.00E+00* & 4.25E+00 & 2.33E+00 \\
\addlinespace
C14 & Mean & 1.76E+03 & 4.42E+12 & 2.24E+06 & 1.58E+05 & 4.78E-01 & 6.38E-01 & 2.10E+02 & 3.40E+12 \\
   & Std  & 6.37E+03 & 3.73E+12 & 6.95E+06 & 7.76E+05 & 1.32E+00 & 1.49E+00 & 3.42E+02 & 1.70E+13 \\
\addlinespace
C15 & Mean & 5.64E+01 & 5.95E+14 & 9.82E+05 & 2.61E+11 & 2.20E+00 & 3.99E-01 & 6.03E+00 & \textbf{3.60E-01} \\
   & Std  & 1.36E+02 & 1.57E+14 & 4.87E+06 & 6.58E+11 & 1.84E+00 & 1.38E+00 & 3.96E+00 & 1.25E+00 \\
\addlinespace
C16 & Mean & \textbf{0.00E+00} & 8.98E-01 & \textbf{0.00E+00} & 6.38E-02 & 7.16E-03 & 7.14E-02* & 1.64E-02 & 6.09E-02 \\
   & Std  & 0.00E+00 & 9.16E-02 & 0.00E+00 & 5.63E-02 & 1.68E-02 & 1.72E-01* & 1.96E-02 & 4.92E-02 \\
\addlinespace
C17 & Mean & \textbf{0.00E+00} & 2.69E+02 & 8.22E+00 & 1.38E+00 & \textbf{0.00E+00} & 6.80E-02* & 3.94E-02 & 1.36E-02 \\
   & Std  & 0.00E+00 & 9.34E+01 & 9.74E+00 & 1.47E+00 & 0.00E+00 & 2.72E-01* & 1.97E-01 & 3.20E-02 \\
\addlinespace
C18 & Mean & \textbf{0.00E+00} & 1.24E+04 & 1.74E+02 & 4.45E+01 & \textbf{0.00E+00} & \textbf{0.00E+00} & \textbf{0.00E+00} & \textbf{0.00E+00} \\
   & Std  & 0.00E+00 & 6.49E+03 & 2.96E+02 & 1.17E+02 & 0.00E+00 & 0.00E+00 & 0.00E+00 & 0.00E+00 \\
\bottomrule
\end{tabular}
\end{sidewaystable}

\begin{table}[htbp]
\centering
\caption{STATISTICAL SIGNIFICANCE ANALYSIS (WILCOXON SIGNED-RANK TEST) OF CCBiNOA AGAINST COMPETING ALGORITHMS ON 10-DIMENSIONAL CEC 2010 CONSTRAINED PROBLEMS ($\alpha = 0.05$)}
\label{tab:wilcoxon_10d}
\begin{tabular}{@{}lcccc@{}}
\toprule
\textbf{CCBiNOA vs.} & \textbf{R+} & \textbf{R-} & \textbf{p-value} & \boldmath$\alpha=0.05$ \\
\midrule
LSHADE44 & 163 & 8 & 0.000738 & YES \\
CAL\_SHADE & 148 & 23 & 0.006491 & YES \\
C2oDE & 171 & 0 & 0.000196 & YES \\
DeCODE & 146 & 25 & 0.008419 & YES \\
CORCO & 127 & 9 & 0.002282 & YES \\
FROFI & 102 & 51 & 0.227385 & NO \\
CCEF & 104 & 67 & 0.420426 & NO \\
\bottomrule
\end{tabular}
\end{table}

\begin{sidewaystable}[htbp]
\centering
\scriptsize
\caption{PERFORMANCE STATISTICS OF CCBiNOA ON THE 30-DIMENSIONAL CEC 2010 CONSTRAINED BENCHMARK PROBLEMS}
\label{tab:cec2010_30d}
\begin{tabular}{@{}lccccccccc@{}}
\toprule
\textbf{Prob.} & \textbf{Metric} & \textbf{CCBiNOA} & \textbf{LSHADE44} & \textbf{CAL\_S} & \textbf{C2oDE} & \textbf{DeCODE} & \textbf{CORCO} & \textbf{FROFI} & \textbf{CCEF} \\
\midrule[1.5pt]  
C1 & Mean & -7.59E-01 & -2.57E-01 & -4.89E-01 & -6.87E-01 & -6.35E-01 & -2.87E-01 & \textbf{-7.82E-01} & -7.36E-01 \\
   & Std  & 1.45E-02 & 2.01E-02 & 1.66E-02 & 5.60E-02 & 6.05E+00 & 5.23E-02 & 3.65E-02 & 6.18E-02 \\
\addlinespace[3pt]  

C2 & Mean & -2.22E+00 & 1.88E+00 & 2.12E+00 & -2.22E+00 & -1.79E+00 & -1.31E+00* & \textbf{-2.27E+00} & -2.26E+00 \\
   & Std  & 2.30E-02 & 2.95E-01 & 3.62E-01 & 7.05E-02 & 2.56E-01 & 0.00E+00* & 6.81E-03 & 1.05E-02 \\
\addlinespace[3pt]

C3 & Mean & 5.07E-04* & 3.73E+13 & 1.54E+02 & 8.53E+08 & 1.98E+14* & 0.00E+00* & 1.01E+01* & 0.00E+00* \\
   & Std  & 8.78E-04* & 4.35E+13 & 3.64E+01 & 4.26E+09 & 7.40E+14* & 0.00E+00* & 1.42E+01* & 0.00E+00* \\
\addlinespace[3pt]

C4 & Mean & NAN & 2.95E-02 & 3.07E+00 & 1.30E+01* & \textbf{1.30E-03} & NaN & 1.32E-04* & 2.56E+00* \\
   & Std  & NAN & 2.17E-02 & 6.16E+00 & 9.32E+00* & 6.93E-04 & NaN & 2.25E-04* & 6.32E+00* \\
\addlinespace[3pt]

C5 & Mean & -4.37E+02 & 5.14E+02 & 4.54E+02* & -1.70E+02 & -2.60E+02 & -3.90E+02* & \textbf{-4.84E+02} & 1.75E+02 \\
   & Std  & 1.55E+02 & 4.62E+01 & 9.77E+01* & 7.34E+01 & 1.09E+02 & 2.43E+01* & 8.62E-04 & 3.19E+02 \\
\addlinespace[3pt]

C6 & Mean & -5.29E+02 & 6.01E+02 & 2.48E+02* & -4.54E+02 & -4.06E+02 & -4.97E+02* & \textbf{-5.31E+02} & -4.37E+02 \\
   & Std  & 5.15E-01 & 5.44E+00 & 1.81E+02* & 5.25E+01 & 7.74E+01 & 3.71E+01* & 8.04E-02 & 1.67E+02 \\
\addlinespace[3pt]

C7 & Mean & 8.31E-01 & \textbf{0.00E+00} & \textbf{0.00E+00} & 1.12E+00 & 2.07E+00 & 1.44E+00 & 7.55E+08 & 1.28E+00 \\
   & Std  & 1.62E+00 & 0.00E+00 & 0.00E+00 & 1.83E+00 & 2.03E+00 & 1.95E+00 & 3.77E+09 & 1.90E+00 \\
\addlinespace[3pt]

C8 & Mean & 8.04E+02 & \textbf{1.16E+01} & 2.00E+02 & 1.23E+03 & 1.15E+03 & 1.98E+01 & 1.78E+02 & 3.47E+01 \\
   & Std  & 1.11E+03 & 3.18E+01 & 3.69E+02 & 3.75E+03 & 2.92E+03 & 4.40E+01 & 2.03E+02 & 7.01E+01 \\
\addlinespace[3pt]

C9 & Mean & 2.82E+04 & 9.54E+13 & 5.76E+11 & 1.98E+12 & 1.88E+03 & 8.36E+11* & 3.20E+01 & \textbf{4.30E-01} \\
   & Std  & 3.98E+04 & 3.53E+13 & 1.19E+12 & 2.58E+12 & 4.40E+03 & 3.13E+12* & 4.66E+01 & 2.15E+00 \\
\addlinespace[3pt]

C10 & Mean & 2.61E+04 & 1.13E+14 & 1.39E+09 & 3.95E+12 & 2.09E+03 & 3.38E+12* & 2.70E+02 & \textbf{3.21E+00} \\
   & Std  & 7.28E+04 & 5.43E+13 & 4.88E+09 & 7.22E+12 & 4.26E+03 & 4.93E+12* & 4.54E+02 & 5.51E+00 \\
\addlinespace[3pt]

C11 & Mean & NAN & -2.38E-04 & -1.02E-04* & 2.83E-04* & \textbf{-3.92E-04*} & NaN & NaN & -3.92E-04* \\
   & Std  & NAN & 1.90E-05 & 9.20E-05* & 4.80E-05* & 0.00E+00* & NaN & NaN & 0.00E+00* \\
\addlinespace[3pt]

C12 & Mean & 2.42E+00* & \textbf{-4.01E-02} & 3.66E-01* & 1.02E+00* & -1.01E+02* & NaN & NaN & -1.99E-01* \\
   & Std  & 4.61E+00* & 3.87E-02 & 5.99E-01* & 3.71E+00* & 2.95E+02* & NaN & NaN & 7.70E-05* \\
\addlinespace[3pt]

C13 & Mean & \textbf{-6.32E+01} & -3.65E+01 & -3.41E+01 & -3.57E+01 & -6.17E+01 & NaN & -5.64E+01 & \textbf{-6.32E+01} \\
   & Std  & 2.16E+00 & 1.75E+00 & 1.76E+00 & 3.40E+00 & 2.15E+00 & NaN & 3.51E+00 & 1.97E+00 \\
\addlinespace[3pt]

C14 & Mean & 1.20E+03 & 1.38E+14 & 1.97E+01 & 7.27E+09 & 2.47E+06 & 2.27E+02 & 5.47E+06 & \textbf{1.28E+00} \\
   & Std  & 5.98E+03 & 4.67E+13 & 2.85E+01 & 3.63E+10 & 4.95E+06 & 5.34E+02 & 2.49E+07 & 1.90E+00 \\
\addlinespace[3pt]

C15 & Mean & 7.77E+01 & 9.63E+14 & 5.31E+02 & 7.83E+12 & 1.12E+04 & 1.04E+13 & 1.16E+02 & \textbf{8.43E-01} \\
   & Std  & 2.31E+02 & 4.48E+14 & 1.41E+03 & 9.96E+12 & 3.43E+04 & 3.81E+13 & 2.19E+02 & 1.72E+00 \\
\addlinespace[3pt]

C16 & Mean & \textbf{1.05E-03} & 1.10E+00 & \textbf{0.00E+00} & 1.58E-01 & 6.01E-02 & 2.25E-02 & 1.81E-02 & 1.18E-02 \\
   & Std  & 3.64E-03 & 1.57E-02 & 0.00E+00 & 3.03E-01 & 1.23E-01 & 5.14E-02 & 4.41E-02 & 3.28E-02 \\
\addlinespace[3pt]

C17 & Mean & \textbf{1.15E-02} & 1.65E+03 & 4.96E+01 & 5.17E+00 & 5.43E-01 & 2.42E-01* & 6.13E-01 & 1.21E-02 \\
   & Std  & 1.64E-02 & 2.18E+02 & 7.66E+01 & 1.16E+01 & 1.89E+00 & 5.31E-01* & 7.07E-01 & 2.68E-02 \\
\addlinespace[3pt]

C18 & Mean & 3.05E-02 & 4.41E+04 & 1.45E+02 & 6.76E+02 & 3.81E-01 & 2.54E+00* & 7.71E-01 & \textbf{0.00E+00} \\
   & Std  & 4.52E-02 & 6.80E+03 & 3.28E+02 & 1.77E+03 & 1.54E+00 & 1.16E+01* & 2.46E+00 & 0.00E+00 \\
\bottomrule[1.5pt]  
\end{tabular}
\end{sidewaystable}

\begin{table}[htbp]
\centering
\caption{STATISTICAL SIGNIFICANCE ANALYSIS (WILCOXON SIGNED-RANK TEST) OF CCBiNOA AGAINST COMPETING ALGORITHMS ON 30-DIMENSIONAL CEC 2010 CONSTRAINED PROBLEMS ($\alpha = 0.05$)}
\label{tab:wilcoxon_30d}
\begin{tabular}{@{}lcccc@{}}
\toprule
\textbf{CCBiNOA vs.} & \textbf{R+} & \textbf{R-} & \textbf{p-value} & \boldmath$\alpha=0.05$ \\
\midrule
LSHADE44 & 163 & 8 & 0.000738 & YES \\
CAL\_SHADE & 148 & 23 & 0.006491 & YES \\
C2oDE & 171 & 0 & 0.000196 & YES \\
DeCODE & 146 & 25 & 0.008419 & YES \\
CORCO & 127 & 9 & 0.002282 & YES \\
FROFI & 102 & 51 & 0.227385 & NO \\
CCEF & 104 & 67 & 0.420426 & NO \\
\bottomrule
\end{tabular}
\end{table}

\begin{figure}[htbp]
    \centering
    \includegraphics[width=0.9\textwidth]{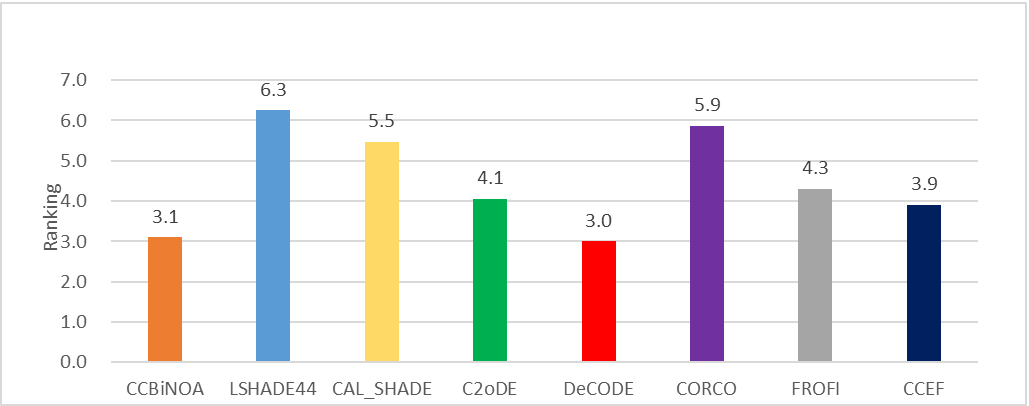}
    \caption{Comparative Friedman ranking results of CCBiNOA against other algorithms on the 10-dimensional CEC 2010 benchmark set.}
    \label{fig:friedman_ranking}
\end{figure}

\begin{figure}[htbp]
    \centering
    \includegraphics[width=0.9\textwidth]{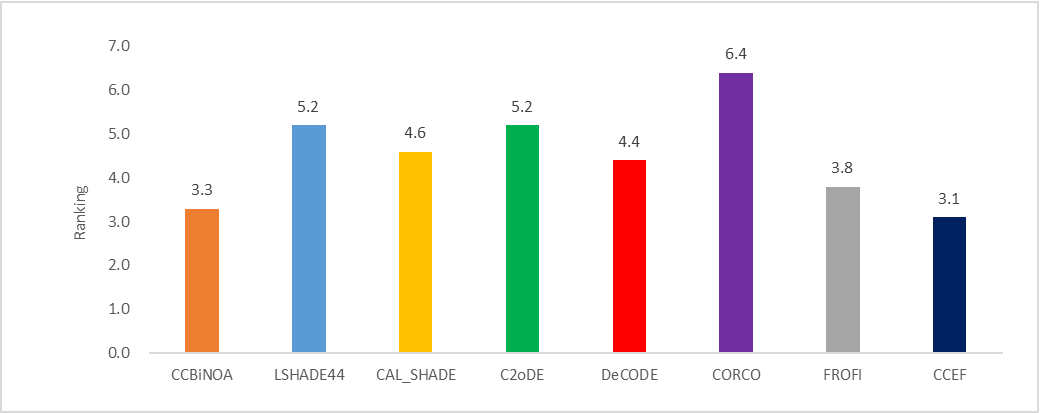}
    \caption{Comparative Friedman ranking results of CCBiNOA against other algorithms on the 30-dimensional CEC 2010 benchmark set.}
    \label{fig:friedman_ranking}
\end{figure}

\section{CONCLUSION}\label{sec4}

To address the dual challenges of sparse feasible regions and conflicts between objective functions and constraints in complex constrained optimization problems—particularly the limitations of the CCEF framework in handling low-dimensional problems with strong constraints—this study proposes a novel algorithm named Competitive-Cooperative Bi-strategy Nutcracker Optimization Algorithm (CCBiNOA). This approach integrates dual search strategies, escape mechanisms, and multi-subpopulation co-evolution to enhance both feasibility preservation and global search capabilities.

Built upon the Nutcracker Optimization Algorithm (NOA), the proposed Bi-strategy Nutcracker Optimization Algorithm (BiNOA) executes two core search strategies in parallel, achieving a superior balance between local exploitation and global exploration. BiNOA is then embedded within the multi-subpopulation cooperative evolutionary framework (CCEF), incorporating diverse constraint-handling techniques and enabling inter-population information sharing and dynamic resource allocation. This design significantly improves adaptability and solving efficiency for constrained problems across various dimensions.

To further strengthen the algorithm’s ability to escape local optima, CCBiNOA introduces both individual-level and population-level escape strategies inspired by Artificial Bee Colony (ABC) and Search-and-Rescue (SAR) mechanisms. These enhancements bolster the algorithm’s robustness and search diversity from multiple levels.

Experimental results validate the outstanding performance of CCBiNOA in solving complex constrained optimization problems. Particularly in low-dimensional scenarios with tight constraints, the algorithm demonstrates rapid convergence and high stability due to its dual-strategy parallelism and hierarchical escape mechanisms. Moreover, in high-dimensional cases, CCBiNOA maintains performance comparable to or surpassing that of state-of-the-art metaheuristics, showcasing strong adaptability and global search robustness.

In conclusion, CCBiNOA not only effectively tackles problems characterized by sparse feasibility and intense constraint conflicts but also exhibits strong generalization and practical application potential. It provides a promising paradigm for building efficient and reliable intelligent constrained optimization frameworks. In the future, this algorithm can be extended to a wide range of real-world optimization scenarios, such as structural design, energy dispatch, industrial manufacturing, and transportation route planning, offering powerful support for solving complex, multi-dimensional, and highly constrained problems.


\section*{CRediT authorship contribution statement}
Jiahao Liu: Conceptualization, Methodology, Writing--original draft, Formal analysis. 
Dexin Liang:  Data Curation, Visualization. 
Zhiping Ouyang: Software, Validation. 
Junhao Peng: Resources, Methodology, Writing - Review \& Editing, Supervision, Funding acquisition. 
\section*{Declaration of competing interest}
The authors declare that they have no known competing financial interests or personal relationships that could have appeared to
influence the work reported in this paper.

\section*{Acknowledgements}
This study was supported by the Basic and Applied Basic Research Foundation of Guangdong province (Grants No.2024A1515011700) (Corresponding author: Junhao Peng.) 

\appendix
\section{The primary workflows of the NOA algorithm and the CCEF framework}\label{secA1}

\textbf{A.1 Nutcracker Optimization Algorithm} 

Initially, NOA randomly generates a population of individuals in the search space using the following equation:

\begin{equation}
X_i^j(0) = U^j + \text{rand} \times (U^j - I_j), \quad i = 1, 2, \ldots, N, \quad j = 1, 2, \ldots, D,
\label{eq:noa_init}
\end{equation}

where $X_i^j(0)$ denotes the $j$-th coordinate of the position of the $i$-th individual, $I_j$ and $U^j$ are the lower and upper bounds of the $j$-th dimension respectively, $\text{rand}$ is a uniformly distributed random number in the range $[0,1]$, $N$ represents the number of individuals in the population, and $D$ denotes the dimensionality of the search space.

After initialization, NOA randomly selects one of the two strategies—foraging and caching or cache search and retrieval—to update the position of the population.

\textbf{1) Foraging and Caching Strategy:} In this search strategy, the process is divided into two main phases: the foraging phase and the caching phase.

\textbf{Foraging Phase (Exploration Strategy 1):} 
In this phase, the nutcracker randomly searches for high-quality seeds (a food source) within a collection area. If no suitable seed is found in the initially selected pine tree, it continues searching until a satisfactory one is located. Once a good seed is found, it is stored in a location far from the collection zone. The search behavior can be characterized by the following iterative equation:

\begin{equation}
X_i(t+1) = 
\begin{cases} 
X_i^j(t), & \text{if } r_1 < r_2, \\[8pt]
\begin{aligned}
&X_m^j(t) + \gamma \cdot (X_A^j(t) - X_B^j(t)) \\
&\quad + \mu \cdot (r^2 \cdot U^j - L^j),
\end{aligned} & \text{if } r_1 \geq r_2, \; t < T/2, \\[8pt]
\begin{aligned}
&X_C^j(t) + \mu \cdot (X_A^j(t) - X_B^j(t)) \\
&\quad + \mu \cdot (r_3 < \delta) \cdot (r^2 \cdot U^j - L^j),
\end{aligned} & \text{if } r_1 \geq r_2, \; t \geq T/2,
\end{cases}
\label{eq:foraging_eq}
\end{equation}

where \( X_i^j(t) \) denotes the \( j \)-th coordinate of the position of the \( i \)-th individual at time \( t \), \( X_m^j(t) \) is the average of \( X_i^j(t) \) over all individuals \( i \), \( X_A^j(t) \), \( X_B^j(t) \), \( X_C^j(t) \) are the \( j \)-th coordinates of the positions for three distinct individuals randomly selected from the population, \( T \) is the maximum number of iterations, \( \gamma \) is a Lévy distributed random number, \( r, r_1, r_2, r_3 \) are random numbers uniformly distributed in the range \([0,1]\), and

\begin{equation}
\mu = 
\begin{cases} 
r_4, & \text{if } \tau_1 < \tau_2, \\ 
r_5, & \text{if } \tau_2 < \tau_3, \\ 
r_6, & \text{if } \tau_1 < \tau_3,
\end{cases}
\label{eq:mu_definition}
\end{equation}

with \( r_4, r_5, r_6 \) being random numbers drawn from a standard normal distribution, a Lévy distribution and a uniform distribution on \([0,1]\), respectively, and \( \tau_1, \tau_2, \tau_3 \) being random numbers uniformly distributed in the range \([0, 1]\). 

In Eq.~(A2), the first condition models the nutcracker's probability of finding a good seed on its initial attempt. The second term represents global random exploration across the search space, while the third term allows for exploration in the vicinity of randomly selected solutions from the population. This combination enhances the algorithm's ability to both cover difficult regions and maintain a global exploration capability. Eq.~(A3) ensures diverse behavior through stochastic selection of search patterns, promoting both exploitation and exploration to avoid local optima and increase solution quality.

\textbf{Caching Phase (Exploitation Strategy 1):} 
In this phase, the nutcracker retrieves seeds cached during the first phase and temporarily stores them elsewhere. This behavior corresponds to the first exploitation stage, and is mathematically described as:

\begin{equation}
\begin{aligned}
X_i^{(new)}(t+1) = 
\begin{cases} 
X_i(t) + \mu \cdot (X_{\text{best}}(t) - X_i(t)) \cdot |\gamma| & \\
\quad + r_1 \cdot (X_A(t) - X_B(t)), & \text{if } \tau_1 < \tau_2, \\ 
X_{\text{best}}(t) + \mu \cdot (X_A(t) - X_B(t)), & \text{if } \tau_1 \geq \tau_2 \equiv \tau_1 < \tau_3, \\ 
X_{\text{best}}(t) \cdot l, & \text{else},
\end{cases}
\label{eq:mu_definition}
\end{aligned}
\end{equation}

where \( X_i^{(new)}(t+1) \) is the new position of the \( i \)-th individual, \( X_{best}(t) \) is the best solution found in the current generation, and \( l \) is a linearly decreasing factor from 1 to 0. This factor diversifies the exploitation operator in NOA, accelerating convergence while reducing the risk of getting trapped in local optima due to unidirectional search.

To balance exploration and exploitation throughout the optimization process, the following fusion equation is applied:

\begin{equation}
X_i(t+1) = 
\begin{cases} 
\text{Eq.~(A2)}, & \text{if } \varphi > P, \\ 
\text{Eq.~(A4)}, & \text{else}.
\end{cases}
\label{eq:mu_definition}
\end{equation}

where \( \varphi \) is a random number uniformly distributed in the range \([0, 1]\), and \( P \) is a parameter that linearly decreases from 1 to 0 over the course of iterations.

\textbf{2) Cache Search and Retrieval Strategy:} Similar to the first strategy, this approach also comprises two main stages: the cache search phase and the retrieval phase.

\textbf {Search Phase (Exploration Stage 2):}During winter, when the trees have shed all their leaves, nutcrackers must begin exploring to find suitable hiding locations. This process is referred to as the second exploration stage. In this phase, nutcrackers rely on spatial memory to locate hidden caches, often using multiple reference objects (RPs) to pinpoint a specific storage site. To simplify this behavior, the NOA algorithm uses only two reference points per hiding location. These reference points are used to generate the initial cache positions in the search space. The reference structure for each individual's hiding location is defined as:

\begin{equation}
RP_S = 
\begin{bmatrix}
RP_{1,1}(t) & RP_{1,2}(t) \\
\vdots & \vdots \\
RP_{N,1}(t) & RP_{N,2}(t)
\end{bmatrix}
\label{eq:rp_matrix}
\end{equation}

where \( RP_{i,1}(t) \) and \( RP_{i,2}(t) \) denote the two reference points of the \( i \)-th individual in generation \( t \). The reference points are generated using the following equations:

\begin{equation}
RP_{i,1}(t) = 
\begin{cases} 
X_i(t) + \alpha \cdot \cos(\theta) \cdot (X_A(t) - X_B(t)) + \alpha \cdot RP, & \text{if } \theta = \pi / 2, \\
X_i(t) + \alpha \cdot \cos(\theta) \cdot (X_A(t) - X_B(t)), & \text{else}, 
\end{cases}
\label{eq:rp_matrix}
\end{equation}

\begin{equation}
RP_{i,2}(t) =
\begin{cases} 
X_i(t) + u \cdot (\alpha \cdot \cos(\theta) \cdot ((U - L) \cdot \tau_1 + L) + \alpha \cdot RP), & \text{if } \theta = \pi / 2, \\
X_i(t) + u \cdot (\alpha \cdot \cos(\theta) \cdot ((U - L) \cdot \tau_1 + L)), & \text{else}, 
\end{cases}
\label{eq:rp_matrix}
\end{equation}

where \( \theta \) denotes the observation angle of the nutcracker, ranging from 0 to \( \pi \). \( RP \) refers to a randomly selected position. \( u \) is a binary vector, and \( \alpha \) is a parameter that linearly decreases from 1 to 0, which helps promote uniform convergence of the NOA algorithm and enables the nutcracker to select appropriate RPs more effectively during subsequent updates. The values of \( u \) and \( \alpha \) are determined by

\begin{equation}
u = 
\begin{cases} 
1, & \text{if } r_2 < P_2, \\ 
0, & \text{else},
\end{cases}
\label{eq:rp_matrix}
\end{equation}

\begin{equation}
\alpha = 
\begin{cases} 
    \left( 1 - \frac{t}{G_{\max}} \right)^\frac{2-t}{G_{\max}}, & \text{if } r_1 < r_2, \\ 
\frac{t}{G_{\max}}^\frac{2}{t}, & \text{else},
\end{cases}
\label{eq:rp_matrix}
\end{equation}

where \( P_2 \) is a parameter that controls the probability of exploring different regions within the global search space. \( G_{\max} \) represents the maximum number of iterations. To prevent the random positions (RPs) from prematurely converging toward a specific optimal solution in the early stages of optimization, the algorithm sets the initial observation angle to \( \theta = \pi/2 \) in Eqs.~(A7) and (A8) as a control strategy.

During the optimization process, all nutcrackers continuously accumulate experience, enabling them to select more appropriate random positions (RPs) over time. Based on the selected RPs, individuals adjust their corresponding solutions or cache locations accordingly. In the NOA algorithm, nutcrackers employ exploration strategies to identify potential regions that may contain near-optimal solutions. As iterations progress, the algorithm focuses its exploration and exploitation efforts around representative RPs to avoid premature convergence. The new position of a nutcracker is updated using the following equation:

\begin{equation}
X_i(t+1) = 
\begin{cases} 
X_{i}(t), & \text{if } f(X_{i}(t)) < f(RP_{i,1}(t)), \\
RP_{i,1}(t), & \text{else},
\end{cases}
\label{eq:rp_matrix}
\end{equation}

where \( f(\cdot) \) represents the objective function of the optimization problem. The purpose of this update rule is to encourage NOA to prioritize search and exploitation within the potentially high-quality region surrounding \( RP_{i,1}(t) \). If no satisfactory solution is found in this area, the algorithm will proceed to explore other regions, such as those around \( RP_{i,2}(t) \), which will be discussed in detail in the following sections.

\textbf{Retrieval Phase (Exploitation Stage 2):} 
This phase, referred to as the second exploitation stage, simulates the process in which nutcrackers retrieve their stored food. When a nutcracker attempts to locate its cached position, it may encounter two main scenarios, as illustrated in Fig.~A1. This behavior is modeled by the following equation:

\begin{equation}
X_i^j(t+1) = 
\begin{cases} 
X_i^j(t), & \text{if } \tau_5 < \tau_6, \\ 
X_i^j(t) + r_1 \cdot (X_{\text{best}}^j(t) - X_i^j(t)) & \\
\quad + r_2 \cdot (RP_{i,1}^j(t) - X_C^j(t)), & \text{else},
\end{cases}
\label{eq:rp_matrix}
\end{equation}

where \( r_1 \) and \( r_2 \) are random values within the range \([0, 1]\). This equation reflects two underlying mechanisms: First, it encourages the nutcracker to intensively exploit potentially high-quality solutions within the search space, thereby enhancing the local search capability of NOA. Second, it guides the nutcracker to explore a broader region for promising solutions, which helps improve the global search ability of the algorithm.

\begin{figure}[htbp]
    \centering
    \includegraphics[width=0.9\textwidth]{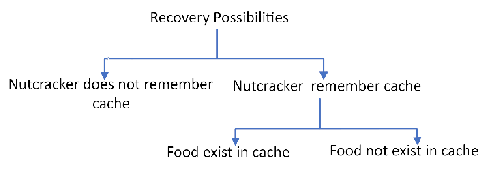}
    \caption{In the first scenario, the nutcracker successfully locates its cache using a random position (RP). At this point, the stored food may still be present or may have already been removed.}
    \label{fig:friedman_ranking}
\end{figure}

To further promote effective exploration and exploitation by NOA in the high-quality region around \( RP_{i,2}^j(t) \), the following equation is proposed:

\begin{equation}
X_i(t+1) = 
\begin{cases} 
X_i(t), & \text{if } f(X_i(t)) < f(RP_{i,2}(t)), \\ 
RP_{i,2}(t), & \text{else},
\end{cases}
\label{eq:rp_matrix}
\end{equation}

Another common scenario is that the nutcracker fails to recall the location of its cached food using \( RP_{i,1}^j(t) \), and instead resorts to \( RP_{i,2}^j(t) \) to search for the target. This process is modeled by

\begin{equation}
X_i^j(t+1) = 
\begin{cases} 
X_i^j(t), & \text{if } \tau_7 < \tau_8, \\ 
X_i^j(t) + r_1 \cdot (X_{\text{best}}^j(t) - X_i^j(t)) & \\
\quad + r_2 \cdot (RP_{i,2}^j(t) - X_C^j(t)), & \text{else},
\end{cases}
\label{eq:rp_matrix}
\end{equation}

where \( r_7 \) and \( r_8 \) are random values within the range \([0, 1]\). The primary condition in Eq.~(A13) facilitates intensified local search in the vicinity of the optimal solution, while the secondary condition encourages the algorithm to explore new regions in a broader search space, thereby enhancing the overall global search capability. The nutcracker's food retrieval behavior illustrated in Fig.~1 can be summarized by the following equation:

\begin{equation}
X_i(t+1) = 
\begin{cases} 
\text{Eq.~(A12)}, & \text{if } \tau_9 < \tau_{10}, \\ 
\text{Eq.~(A14)}, & \text{else},
\end{cases}
\label{eq:rp_matrix}
\end{equation}

where \( \tau_9 \) and \( \tau_{10} \) are random values within the range \([0, 1]\). In Eq.~(A15), the first case represents the scenario where the nutcracker successfully recalls the location of its cached food, while the second case reflects the failure to recall this location. To coordinate the exploration behavior based on the first and second random positions (RPs), the following equation is introduced as a regulation mechanism:

\begin{equation}
X_i(t+1) = 
\begin{cases} 
\text{Eq.~(A11)}, & \text{if } f(\text{Eq.~(A12)}) < f(\text{Eq.~(A14)}), \\ 
\text{Eq.~(A13)}, & \text{else},
\end{cases}
\label{eq:rp_matrix}
\end{equation}

To achieve a coordinated transition between the search and exploitation phases, the following equation is introduced to link the cache searching stage with the food retrieval stage.

\begin{equation}
X_i(t+1) = 
\begin{cases} 
\text{Eq.~(A15)}, & \text{if } \phi < P_3, \\ 
\text{Eq.~(A16)}, & \text{else},
\end{cases}
\label{eq:rp_matrix}
\end{equation}

where \( \phi \) is a random number ranging from 0 to 1, and \( P_3 \) is a parameter within the interval \([0, 1]\). To ensure better solutions are propagated to the next generation, an update selection strategy is proposed. The specific formulation of this strategy is as follows:

\begin{equation}
X_i(t+1) = 
\begin{cases} 
X_i(t+1), & \text{if } f(X_i(t+1)) < f(X_i(t)), \\
X_i(t), & \text{else},
\end{cases}
\label{eq:rp_matrix}
\end{equation}

The pseudocode of the NOA algorithm is presented in Algorithm~4.

\begin{algorithm}
\caption{Pseudo code of NOA}
\label{alg:noa}
\begin{algorithmic}[1]
\Require{$N$: Population size, $U$: Upper bound, $L$: Lower bound, $t$: Current iteration, $T$: Maximum iterations}
\Ensure{$X_{\text{best}}$: the best solution}
\State Randomly initialize a population of $N$ individuals according to Eq.~(A2)
\State Evaluate each solution and identify the best solution $X_{\text{best}}$
\State Set $t = 1$
\While{$t < T$}
    \State Generate two random numbers, $n$ and $m$, uniformly distributed in $[0, 1]$
    \For{$i = 1$ to $N$}
        \If{$\text{rand} < \text{rand}$} \Comment{Compare two random numbers}
            \State Generate the value $\mu$ using Eq.~(A3)
            \State Update the position of each individual using Eq.~(A5)
        \Else
            \State Generate the RP matrix based on Eqs.~(A6), (A7), and (A8)
            \State Update the position of each individual using Eq.~(A17)
        \EndIf
        \State Update the entire population using Eq.~(A18)
    \EndFor
    \State $t = t + 1$
\EndWhile
\State \Return $X_{\text{best}}$
\end{algorithmic}
\end{algorithm}

\textbf{A.2 CCEF framework}

In the CCEF framework, the memory matrix \( R \) is utilized to update the selection probabilities. The update rule is defined as follows:

\begin{equation}
P_t = 
\begin{cases} 
\frac{1}{T}, & \text{if } g \leq \beta \cdot G_{\max}, \\ 
p_{\min} + \frac{(1 - p_{\min} \cdot \sum_{i=1}^{RH} R_{t,i})}{\sum_{i=1}^T \sum_{j=1}^{RH} R_{t,j}}, & \text{else},
\end{cases}
\label{eq:rp_matrix}
\end{equation}

where \( p_{\min} \) denotes the minimum selection probability, set to 0.1. In the early stages of evolution, each CHT population has an equal probability of being selected as the primary population, which depends on the parameter \( \beta \).

The matrix \( R \) is of size \( RH \times 4 \) and is initialized as a zero matrix. Its structure is as follows:

\begin{table}[htbp]
\centering
\caption{Structure of Reward Memory in CCEF}
\label{tab:reward_memory}
\begin{tabular}{lcccc}
\toprule
Memory & Index 1 & Index 2 & \ldots & Index RH \\
\midrule
CHT1 & $R_{1,1}$ & $R_{1,2}$ & \ldots & $R_{1,RH}$ \\
CHT2 & $R_{2,1}$ & $R_{2,2}$ & \ldots & $R_{2,RH}$ \\
CHT3 & $R_{3,1}$ & $R_{3,2}$ & \ldots & $R_{3,RH}$ \\
CHT4 & $R_{4,1}$ & $R_{4,2}$ & \ldots & $R_{4,RH}$ \\
\bottomrule
\end{tabular}
\end{table}

The values in the matrix are updated using the following equation:

\begin{equation}
R_{t,g} = \alpha \cdot R_{t,g}^{b} + (1 - \alpha) \cdot R_{t,g}^{p}
\label{eq:rp_matrix}
\end{equation}

where the global reward \( R_{t,g}^{b} \) measures the contribution of a population's individuals to improving the current global best solution, while the population reward \( R_{t,g}^{p} \) evaluates the evolutionary efficiency of the \( i \)-th population itself. In other words, if a particular CHT population frequently contributes to enhancing the global best solution, it should be granted more evolutionary opportunities; similarly, if its individuals exhibit faster evolutionary progress, the population should be assigned a higher selection probability. The specific calculation methods for \( R_{t,g}^{b} \) and \( R_{t,g}^{p} \) are detailed as follows:

\begin{equation}
R_{t,g}^b = 
\begin{cases} 
1, & x_{g+1}^* \prec x_g^*, \\ 
0, & \text{else},
\end{cases}
\label{eq:rp_matrix}
\end{equation}

\begin{equation}
R_{t,g}^p = \frac{\sum_{i=1}^N (x_{i,g+1} \prec x_{i,g})}{N}
\label{eq:rp_matrix}
\end{equation}

where \( x_g^* \) denotes the global best solution in the \( g \)-th generation. The symbol “\(\prec\)” represents the relationship between the objective value and the constraint violation (CV). Specifically, \( X_1 \prec X_2 \) returns true if \( G(X_1) < G(X_2) \), or if \( G(X_1) = G(X_2) \) and \( F(X_1) < F(X_2) \); otherwise, it returns false. In this context, \( F \) denotes the objective function, and \( G \) represents the constraint violation function.

To enhance the search capability, a heuristic and history-based Differential Evolution operator (EO) is designed and embedded into the CCEF framework. This operator consists of two search strategies. The strategy selection follows the rule described below:

\begin{equation}
\eta_{i,k} = 
\begin{cases} 
0.9, & \text{if } \left( 1 \leq \text{rank}_i \leq \frac{N}{2}, k = 1 \right) \text{ or } \left( \frac{N}{2} < \text{rank}_i \leq N, k = 2 \right), \\ 
0.1, & \text{else},
\end{cases}
\label{eq:rp_matrix}
\end{equation}

where \( \eta_{i,k} \) denotes the probability that the \( i \)-th individual selects the \( k \)-th search strategy, and \( \text{rank}_i \) represents the ranking of individual \( i \) within the population. The ranking of each individual is determined by the selected primary CHT. Specifically, individuals with higher ranks are more likely to be updated using Strategy 1, while those with lower ranks tend to adopt Strategy 2. The two search strategies are defined as follows:

Search Strategy 1:

\begin{equation}
u_i = x_i + \text{rand} \cdot (x_{r1} - x_i) + F \cdot (x_{r2} - x_{r3})
\label{eq:rp_matrix}
\end{equation}

Search Strategy 2:

\begin{equation}
\nu_i = x_{r_1} + F \cdot (x_{r_1} - x_{\text{best}}) + F \cdot (x_{r_2} - s_{r_3})
\label{eq:rp_matrix}
\end{equation}

\begin{equation}
u_{i,j} = 
\begin{cases} 
v_{i,j}, & \text{if } \text{rand} < CR, \; j = 1, \dots, D \\ 
& \text{or } j = j_{\text{rand}}, \\ 
x_{i,j}, & \text{else},
\end{cases}
\label{eq:rp_matrix}
\end{equation}

where \( u_i \) denotes the \( i \)-th individual in the newly generated offspring population \( O \); \( x_{r_1}, x_{r_2}, x_{r_3} \) are individuals randomly selected from the parent population \( P \); \( x_{\text{best}} \) is randomly chosen from the top \( 100 \times p\% \) individuals in \( P \), evaluated by the corresponding CHT; \( s_{r_3} \) is randomly selected from the union of \( P \) and the elite archive \( A \), where \( A \) stores the individuals eliminated from \( P \) in each generation. The variable \( \text{rand} \) is a uniformly distributed random number in \([0,1]\), and \( j_{\text{rand}} \) is a random integer in \([1, D]\). The mutation factor \( F \) is selected from the set \(\{0.6, 0.8, 1.0\}\), and the crossover rate \( CR \) is chosen from \(\{0.1, 0.2, 1.0\}\).

\section{Characteristics of benchmark constrained functions and parameter settings of the CCBiNOA}\label{secB1}

The first set of benchmark test functions consists of 13 constrained optimization problems [23]. The characteristics of these problems are summarized in Table B1, where \( n \) denotes the dimensionality of each function, and \( \rho \) represents the ratio of the feasible region to the total search space. LI, NI, NE, and LE indicate the numbers of linear inequality constraints, nonlinear inequality constraints, nonlinear equality constraints, and linear equality constraints, respectively.

The second set of benchmark test functions is derived from the IEEE CEC 2010 suite and consists of 18 scalable constrained optimization problems, with dimensionalities set to 10 and 30 [24]. Table B2 summarizes the characteristics of each problem. From left to right, the table includes the problem index, objective function type, type and number of equality constraints, type and number of inequality constraints, and the ratio of feasible solution space to the total search space under 10-dimensional and 30-dimensional settings.

Table B3 presents the parameter configurations of the CCBiNOA algorithm for both groups of benchmark test functions. These configurations include the population size (\( N \)), the maximum number of function evaluations (\( \text{maxFEs} \)), and other critical control parameters. For different problem dimensions and function types, most of the algorithm's parameters remain unchanged. Only the maximum number of function evaluations is adjusted appropriately based on the complexity of the problem (e.g., dimensionality), in order to ensure the algorithm maintains robust search capability and stability across varying problem scales.

\setcounter{table}{0}
\renewcommand{\thetable}{B\arabic{table}}
\begin{table}[htbp]
\centering
\caption{CHARACTERISTICS OF THE 13 BENCHMARK CONSTRAINED OPTIMIZATION PROBLEMS}
\label{tab:benchmark13}
\begin{tabular}{lccccccccc}
\toprule
Problem & $n$ & Type of $f(x)$ & $\rho(\%)$ & LI & NI & NE & LE & $a$ & Optimal value \\
\midrule
g01 & 13 & Quadratic & 0.0003 & 9 & 0 & 0 & 0 & 6 & -15.00000 \\
g02 & 20 & Nonlinear & 99.9695 & 1 & 1 & 0 & 0 & 1 & -0.803619 \\
g03 & 10 & Polynomial & 0.0000 & 0 & 0 & 1 & 0 & 1 & -1.000500 \\
g04 & 5 & Quadratic & 26.9356 & 0 & 6 & 0 & 0 & 2 & -30665.53 \\
g05 & 4 & Cubic & 0.0000 & 2 & 0 & 3 & 0 & 3 & 5126.4967 \\
g06 & 2 & Cubic & 0.0064 & 0 & 2 & 0 & 0 & 2 & -6961.814 \\
g07 & 10 & Quadratic & 0.0003 & 3 & 5 & 0 & 0 & 6 & 24.3062 \\
g08 & 2 & Nonlinear & 0.8640 & 0 & 2 & 0 & 0 & 0 & -0.095825 \\
g09 & 7 & Polynomial & 0.5256 & 0 & 4 & 0 & 0 & 2 & 680.630 \\
g10 & 8 & Linear & 0.0005 & 3 & 3 & 0 & 0 & 6 & 7049.248 \\
g11 & 2 & Quadratic & 0.0000 & 0 & 0 & 1 & 0 & 1 & 0.749900 \\
g12 & 3 & Quadratic & 0.0197 & 0 & 93 & 0 & 0 & 0 & -1.000000 \\
g13 & 5 & Nonlinear & 0.0000 & 0 & 0 & 3 & 0 & 3 & 0.0539415 \\
\bottomrule
\end{tabular}
\end{table}

\begin{sidewaystable}[htbp]
\centering
\small
\caption{CHARACTERISTICS OF BENCHMARK CONSTRAINED FUNCTIONS FROM CEC 2010}
\label{tab:cec2010_benchmark_horizontal}
\begin{tabular}{@{}lccccc@{}}
\toprule
\textbf{Problem} & \textbf{Objective Type} & \textbf{Equality Constraints} & \textbf{Inequality Constraints} & \textbf{Feasibility Ratio} \\
& & \textbf{(Type/Number)} & \textbf{(Type/Number)} & \textbf{(10D/30D)} \\
\midrule
C01 & Non separable & - / 0 & Non-separable / 2 & 0.997689 / 1.000000 \\
C02 & Separable & Separable / 1 & Separable / 2 & 0 / 0 \\
C03 & Non separable & Non separable / 1 & - / 0 & 0 / 0 \\
C04 & Separable & Mixed / 4 & - / 0 & 0 / 0 \\
C05 & Separable & Separable / 2 & - / 0 & 0 / 0 \\
C06 & Separable & Rotated / 2 & - / 0 & 0 / 0 \\
C07 & Non separable & - / 0 & Separable / 1 & 0.505123 / 0.503725 \\
C08 & Non separable & - / 0 & Rotated / 1 & 0.379512 / 0.375278 \\
C09 & Non separable & Separable / 1 & - / 0 & 0 / 0 \\
C10 & Non separable & Rotated / 1 & - / 0 & 0 / 0 \\
C11 & Rotated & Non separable / 1 & - / 0 & 0 / 0 \\
C12 & Separable & Non separable / 1 & Separable / 1 & 0 / 0 \\
C13 & Separable & - / 0 & Mixed / 3 & 0 / 0 \\
C14 & Non separable & - / 0 & Separable / 3 & 0.003112 / 0.006123 \\
C15 & Non separable & - / 0 & Rotated / 3 & 0.003210 / 0.006023 \\
C16 & Non separable & Separable / 2 & Mixed / 3 & 0 / 0 \\
C17 & Non separable & Separable / 1 & Non separable / 2 & 0 / 0 \\
C18 & Non-separable & Separable / 1 & Separable / 1 & 0.000010 / 0 \\
\bottomrule
\end{tabular}
\end{sidewaystable}

\begin{table}[htbp]
\centering
\small
\caption{PARAMETER SETTINGS OF THE CCBiNOA ALGORITHM ON TWO SETS OF BENCHMARK TEST FUNCTIONS}
\label{tab:parameter_settings}
\begin{tabular}{@{}lccccccccc@{}}
\toprule
Test functions & $\alpha$ & $\beta$ & $T$ & $G_{\max}$ & $\varepsilon$ & $RH$ & $P_3$ & $N$ & maxFE \\
\midrule
13 benchmark functions & 0.2 & 0.2 & 10 & 800 & $1\times10^{-3}$ & 2 & 0.05 & 20 & $20000N$ \\
CEC 2010 (10D) & 0.2 & 0.2 & 10 & 800 & $1\times10^{-3}$ & 2 & 0.05 & 20 & $20000N$ \\
CEC 2010 (30D) & 0.2 & 0.2 & 10 & 800 & $1\times10^{-3}$ & 2 & 0.05 & 20 & $60000N$ \\
\bottomrule
\end{tabular}
\end{table}
\section*{Data Availability Statement}
The data that support the findings of this study are available from the corresponding author upon reasonable request.

 \bibliographystyle{elsarticle-num} 
  \bibliography{sn-bibliography}






\end{document}